\documentclass{article}
\usepackage{iclr2027/iclr2027_conference,times}
\usepackage{amsmath,amssymb,graphicx,booktabs,microtype}
\usepackage{hyperref}
\usepackage{url}

\title{Propagation-Aware Roll-in Training for Long-Horizon World Model Prediction}
\author{
Yunxuan Fang\\
Beihang University\\
\texttt{micro@buaa.edu.cn}\\
\And
Zeshan Ma\\
Beihang University\\
\texttt{sy2524114@buaa.edu.cn}\\
\And
Yangyang Zuo\\
Beihang University
}
\iclrfinalcopy
\begin{document}
\maketitle

\begin{abstract}
World models support planning and decision-making by predicting the future consequences of actions, yet their reliability over extended horizons depends on how errors evolve under recursive prediction. We investigate this process by separating newly introduced prediction errors from the propagation of existing errors and distinguishing physical perturbations from model-generated deviations. This analysis motivates propagation-aware roll-in training (PAT), which augments multi-step dynamics training with offline predictions from a frozen reference model, paired with the time-aligned continuation of their originating trajectories. PAT modifies the training input distribution while preserving the student architecture and inference cost. In eight paired HalfCheetah experiments, PAT reduces horizon-averaged propagation MSE in seven seeds, with a median relative reduction of 10.12\% (95\% bootstrap interval: 1.04--19.96\%). Mean 50-step NRMSE decreases by 25.73\%, with a paired interval spanning zero. State-swap experiments attribute the improvement in the examined divergence cases to the states visited before divergence, suggesting that training on prediction-induced deviations can improve long-horizon reliability through changes in the rollout distribution.
\end{abstract}

\section{Introduction}
Learned world models enable agents to predict the consequences of actions and simulate future interactions \citep{ha2018,hafner2025,hansen2024}. In continuous control, the reliability of an action-conditioned rollout depends not only on the quality of the learned local transition, but also on how the transition behaves when its input is a previous prediction. The latter distribution changes with the model and the rollout horizon.

We observe this distinction even for small neural dynamics models trained on low-dimensional simulator observations. On Reacher, a model with better one-step accuracy can exhibit substantially worse 50-step prediction. On HalfCheetah, otherwise accurate models occasionally produce extreme trajectories that dominate pooled long-horizon errors. An exact decomposition of the recursive prediction error shows that these events are associated with large propagation terms rather than a corresponding increase in the local prediction error on ground-truth observations. Moreover, the same family of models substantially underestimates the response to legitimate physical perturbations. Low sensitivity to a physical intervention and large amplification along a model-generated error direction can therefore coexist.

These observations suggest that improving local prediction accuracy alone is insufficient to ensure reliable long-horizon rollouts. Although conventional multi-step training exposes a model to its own predictions within a finite training horizon, its rollouts are typically initialized from ground-truth observations, leaving prediction-induced deviations at rollout initialization insufficiently represented.

Building on self-correcting prediction and learning under induced input distributions \citep{ross2011,bengio2015,talvitie2014,venkatraman2015,talvitie2017}, we propose propagation-aware roll-in training (PAT) to explicitly incorporate structured prediction errors into the training input distribution. PAT constructs a fixed bank of predicted observations from a frozen reference model at multiple roll-in depths and supervises each observation using the time-aligned continuation of its originating physical trajectory. This design extends the coverage of prediction-induced inputs while preserving the conventional multi-step objective and inference architecture.

Our contributions are threefold:
\begin{itemize}
\item We characterize long-horizon prediction through exact recursive error decomposition, directional propagation analysis, and controlled physical interventions, distinguishing local prediction accuracy, physical response fidelity, and the propagation of model-generated errors.
\item We propose propagation-aware roll-in training (PAT), which incorporates structured prediction-induced deviations through offline multi-depth roll-in observations and time-aligned, same-branch supervision, without additional inference overhead.
\item In matched-budget HalfCheetah experiments across eight paired seeds, PAT reduces recursive error propagation and improves aggregate long-horizon prediction performance. Shared-input and state-swap diagnostics distinguish improved continuation from erroneous inputs from divergence prevention in the examined cases.
\end{itemize}

\section{Related Work}
\paragraph{World models and model rollouts.}
Learned dynamics enable agents to use simulated experience for behavior learning and planning. Early world models combine compressed observations with recurrent dynamics \citep{ha2018}, while DreamerV3 learns behaviors from trajectories imagined in a latent state space \citep{hafner2025}. TD-MPC2 uses latent dynamics for trajectory optimization in continuous control \citep{hansen2024}. The reliability of simulated trajectories is closely tied to the accumulation of model errors. In model-based policy optimization, \citet{janner2019} address this problem by branching short model rollouts from real experience, limiting the horizon over which inaccurate predictions affect policy learning.

\paragraph{Learning under prediction-induced distribution shift.}
A recurrent difficulty in sequential prediction is that a learner encounters inputs determined by its own previous outputs. DAgger addresses the analogous problem in imitation learning by aggregating expert-labeled states visited by the learner \citep{ross2011}. Scheduled sampling gradually mixes generated and ground-truth inputs during sequence training \citep{bengio2015}. For learned dynamics, \citet{talvitie2014} introduce hallucinated replay to expose the model to its own predictions, while \citet{venkatraman2015} formulate multi-step time-series prediction as an imitation learning problem and derive performance guarantees for their iterative training procedure. \citet{talvitie2017} further relate self-correction to model-based reinforcement learning performance. PAT builds on these self-correcting prediction approaches while emphasizing a fixed, offline distribution of multi-depth roll-in observations. Rather than updating the roll-in distribution throughout student optimization, PAT generates structured deviations using a frozen reference model and associates them with time-aligned targets from physically valid source trajectories. This design enables controlled comparisons between clean physical augmentation and prediction-induced input replacement under matched training budgets.

\paragraph{Dynamics responses.}
The accuracy of a learned transition also depends on how its outputs vary with changes in its inputs. Sobolev training incorporates target derivatives into the regression objective, providing supervision of local sensitivities alongside function values \citep{czarnecki2017}. In recursive prediction, these sensitivities interact with the directions of previously accumulated errors. This motivates examining both the response to controlled physical interventions and the propagation of deviations generated by the model itself.

\section{Method}
\label{sec:method}

\subsection{Recursive error propagation}
\label{sec:analysis}
Let $z_t\in\mathbb R^d$ and $u_t\in\mathbb R^m$ denote observations and actions standardized using training-set statistics. Observations need not contain the complete physical simulator state. A learned transition $f_\theta$ produces $\hat z_{t+1}=f_\theta(\hat z_t,u_t)$, starting at a true observation. Denote its $h$-step composition under an action sequence $U$ by $F_\theta^h(x;U)$, with $F_\theta^0(x)=x$.

\paragraph{Exact decomposition.}
Writing $e_t=\hat z_t-z_t$, define the local error and propagation term
\begin{align}
\delta_t &= f_\theta(z_t,u_t)-z_{t+1},\\
p_t &= f_\theta(z_t+e_t,u_t)-f_\theta(z_t,u_t).
\end{align}
The local term measures the error introduced even when the input is correct, whereas the propagation term measures the change in the same model's output caused by the preceding prediction error. Adding and subtracting the prediction at the true observation gives
\begin{equation}
e_{t+1}=\delta_t+p_t.
\label{eq:decomp}
\end{equation}
Consequently,
\begin{equation}
\|e_{t+1}\|^2=\|\delta_t\|^2+\|p_t\|^2+2\langle\delta_t,p_t\rangle .
\end{equation}
At the first transition from a true observation, $e_t=0$ and $p_t=0$, so the error comes entirely from $\delta_t$. Subsequent transitions feed previous predictions back into the model, introducing a propagation term that can reinforce or partially cancel the local error depending on the alignment of $\delta_t$ and $p_t$. Models with similar local prediction accuracy can thus exhibit substantially different error trajectories.

\paragraph{Directional propagation.}
For a differentiable transition, let $J_t=\partial_z f_\theta(z_t,u_t)$ and $r_t=p_t-J_te_t$. The directional gain $g_t=\|p_t\|/\|e_t\|$ is defined for $e_t\ne0$. The local spectral norm bounds the linearized gain, whereas the measured $g_t$ includes nonlinear behavior in the actual error direction. With $\Phi(t+h,j)=J_{t+h-1}\cdots J_j$ and $\Phi(j,j)=I$, the recurrence gives
\begin{equation}
e_{t+h}=\Phi(t+h,t)e_t+
\sum_{k=t}^{t+h-1}\Phi(t+h,k+1)(\delta_k+r_k).
\label{eq:finite}
\end{equation}
For a clean initial observation, the initial-error term vanishes, but new errors continue to enter at every step. This motivates examining the model's behavior on erroneous inputs rather than only its accuracy on true observations.

\subsection{Physical versus prediction perturbations}
For two physically valid trajectories $z_h^0,z_h^\epsilon$ generated under the same actions, the target physical response is $q_h=z_h^\epsilon-z_h^0$. The corresponding predicted response is $\hat q_h=F_\theta^h(z_0^\epsilon;U)-F_\theta^h(z_0^0;U)$. For model-generated deviations $e_t$, we evaluate continuation from the predicted observation against the future of its originating trajectory, which also provides the supervision targets for roll-in training.

\begin{figure*}[t]
\centering
\includegraphics[width=0.88\textwidth]{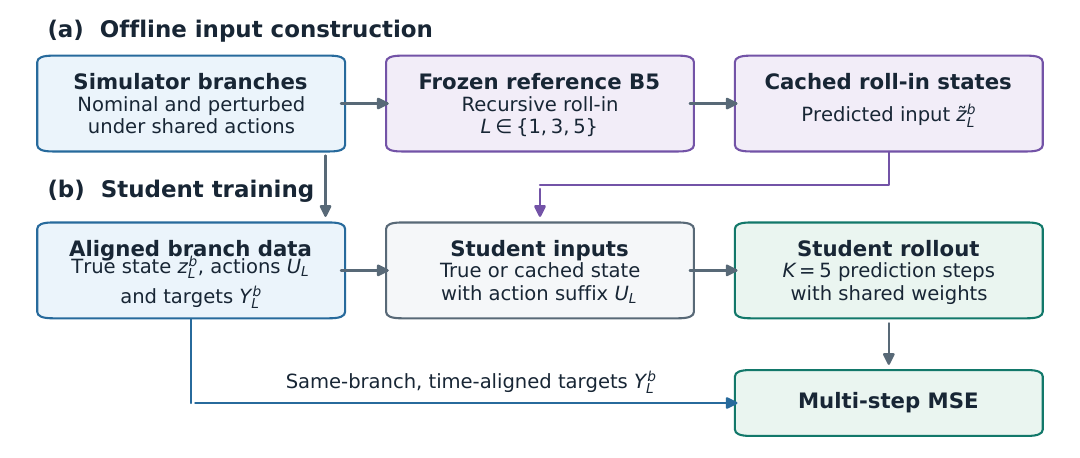}
\caption{PAT training. The frozen reference generates roll-in observations offline on nominal and perturbed simulator branches. The student uses shared weights to predict the time-aligned continuation of the same branch. Only the student is used at inference.}
\label{fig:method}
\end{figure*}

\subsection{Propagation-aware roll-in training}
An ordinary $K$-step training objective minimizes errors along a student rollout initialized from a true observation. PAT retains this objective but replaces a fraction of the initial observations with predictions obtained at different horizons from a frozen reference (Figure~\ref{fig:method}).

\paragraph{Physically valid source branches.}
At a training-set simulator snapshot, we restore the integration state and perturb selected generalized positions or velocities. Nominal and perturbed branches are independently simulated under a common action sequence. Perturbations use both signs and magnitudes of $10^{-3}$, $10^{-2}$ and $10^{-1}$ times the corresponding training-set physical scales. Recomputing observations through the simulator preserves dependencies such as trigonometric and geometric features. We accept nominal replays within the configured 0.001 replay tolerance and use 256 training anchors and 3,072 perturbed branches per environment.

\paragraph{Frozen roll-in and aligned supervision.}
Let $\bar\theta$ denote a fixed reference transition trained with the ordinary multi-step objective. For branch $b$ and depth $L$ we compute
\begin{align}
\tilde z_L^b&=F_{\bar\theta}^L(z_0^b;U_{0,L}),\\
Y_L^b&=(z_{L+1}^b,\ldots,z_{L+K}^b),\\
U_L&=(u_L,\ldots,u_{L+K-1}).
\end{align}
The bank stores both clean tuples $(z_L^b,U_L,Y_L^b)$ and roll-in tuples $(\tilde z_L^b,U_L,Y_L^b)$. The predicted initial observation replaces the clean one without changing the associated actions or future labels. We use $L\in\{1,3,5\}$ and $K=5$, requiring a maximum of ten simulator transitions per branch. Unlike independent additive input noise, these errors arise from actual recursive dynamics predictions and retain the dependencies between observation components induced by the reference model.

\subsection{Student optimization}
For a minibatch of $B$ clean or roll-in inputs $x_i$, we minimize
\begin{equation}
\mathcal L(\theta)=\frac{1}{BKd}
\sum_{i=1}^{B}\sum_{k=1}^{K}
\|F_\theta^k(x_i;U_i)-Y_{i,k}\|^2.
\label{eq:loss}
\end{equation}
Reference predictions are cached before student optimization. Gradients pass through the student rollout only. At inference, the student is used exactly like a conventional recursive dynamics model; neither the reference nor the simulator is required.

To isolate input replacement from additional physical data, we train three student groups. Each update samples 64 ordinary windows and 16 paired auxiliary branches, yielding 96 starting observations and 480 predicted positions. The B5 control repeats the nominal branch in both auxiliary slots. B5+Aug uses the two clean observations. PAT replaces both clean inputs of eight auxiliary pairs with the corresponding frozen predictions (one sixth of all inputs). Student architecture, initialization within each seed, sampling and number of updates are matched. The comparison between B5+Aug and PAT preserves all per-slot actions and targets.

\section{Experiments}
\subsection{Setup and metrics}
We use Reacher-v5 (10 observation dimensions, 2 action dimensions) and HalfCheetah-v5 (17 and 6) from Gymnasium and MuJoCo \citep{towers2024,todorov2012}. Each initial dataset contains 200,000 transitions with temporally correlated bounded random actions (previous-action weight 0.9), split by episode into 80/10/10\% train/validation/test. Reacher and HalfCheetah episodes have collection limits of 100 and 1,000 steps, respectively.

The initial baseline study compares persistence (B0), linear regression (B1), direct one-step MLP (B2), residual one-step MLP (B3), GRU (B4) and direct five-step MLP (B5). Neural baselines use five seeds (42--46), AdamW, learning rate $10^{-3}$, batch size 256 and 100 epochs. MLPs have two 128-unit SiLU layers; the GRU has 128 hidden units.

The main PAT evaluation uses HalfCheetah, the same direct MLP student, AdamW with learning rate $10^{-3}$, gradient norm clipping at 10, and 40,000 updates. The frozen reference is the initial B5 model with seed 42. Eight paired student seeds are 42--47, 1729 and 3407. Seed 44 is trained on CPU and the others on Tesla T4, with the backend matched across arms within each seed. All final predictions are evaluated on CPU. The evaluation panel contains 18,960 valid 50-step starting windows from 20 episodes. These episodes were inspected in earlier baseline analyses; final student weights were frozen before evaluation on this panel. An additional 100 separately collected episodes serve as an extended validation panel.

For $N$ windows, we report pooled normalized RMSE
\begin{equation}
\mathrm{NRMSE}(h)=\sqrt{\frac{1}{Nd}\sum_i\|e_{i,h}\|^2}
\end{equation}
and horizon-averaged propagation MSE
\begin{equation}
M_p=\frac{1}{HNd}\sum_{h=1}^{H}\sum_i\|p_{i,h-1}\|^2,\quad H=50 .
\end{equation}
We also report the median and 99.9th percentile of the window-level error $\|e_{i,h}\|/\sqrt d$. Sustained divergence is a window with three consecutive steps above a normalized error of 10. The prespecified primary endpoint is pooled NRMSE at $H=50$. Uncertainty is estimated using 2,000 crossed bootstrap replicates of complete episodes and paired student seeds.

\begin{figure*}[t]
\centering
\includegraphics[width=0.87\textwidth]{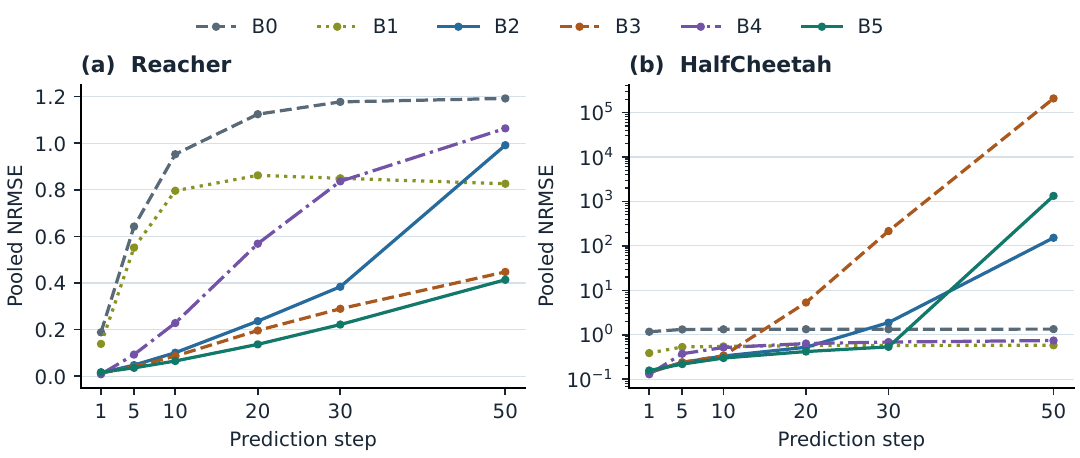}
\caption{Baseline open-loop prediction. Curves report mean pooled NRMSE over five training seeds. HalfCheetah uses a logarithmic vertical scale.}
\label{fig:baseline}
\end{figure*}

\subsection{One-step accuracy and long-horizon error}
Figure~\ref{fig:baseline} illustrates the reversal of model rankings across horizons. On Reacher, the GRU and B5 achieve one-step NRMSE of 0.0083 and 0.0170, respectively, but their 50-step errors are 1.0637 and 0.4139. Increasing the B2 width from 64 to 256 changes the 50-step NRMSE from 5.9588 to 0.6020 while one-step errors remain close to 0.015.

HalfCheetah exhibits heavier-tailed errors. B2, B3 and B5 have mean 50-step NRMSE of 152.15, approximately $2.07\times10^5$ and 1333.87, compared with across-seed medians of approximately 0.575, 3.285 and 0.538. In three selected divergent runs, the sustained divergence windows account for more than 99.9998\% of the endpoint squared error.

\begin{figure*}[t]
\centering
\includegraphics[width=0.87\textwidth]{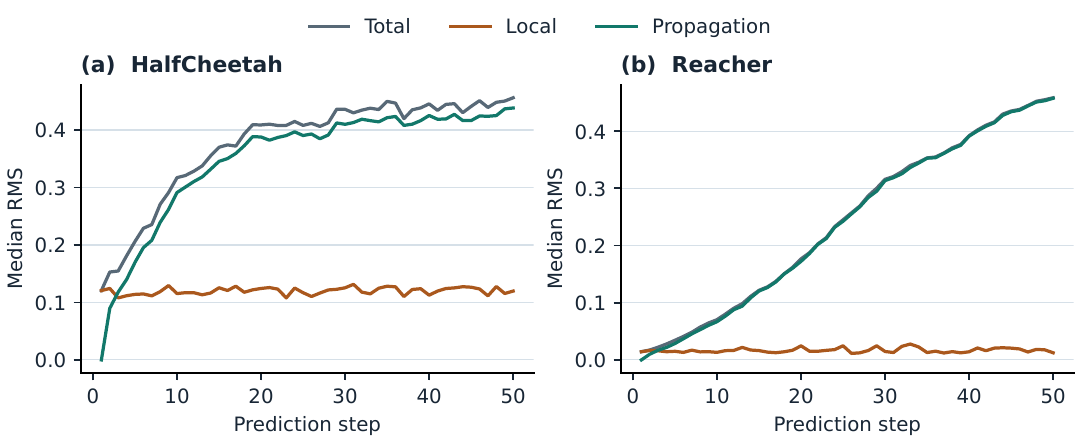}
\caption{Exact error decomposition on the validation panels. Each curve is the median of pooled RMS values across 15 final models (B2, B3 and B5, five seeds each). Components are aggregated separately.}
\label{fig:decomp}
\end{figure*}

\subsection{Propagation and physical response}
At horizon 20, the cross-model median propagation RMS is 0.388 versus local RMS 0.124 on HalfCheetah, and 0.172 versus 0.025 on Reacher (Figure~\ref{fig:decomp}). Near the onset of selected HalfCheetah divergence events, local RMS remains between 0.09 and 0.32 while propagation RMS reaches 10.78--13.28. Although local Jacobian spectral norms are generally above one, only about 34\% of measured error directions exhibit gain above one on the validation panel. Linearization residuals increase around severe divergence.

\begin{figure*}[t]
\centering
\includegraphics[width=0.78\textwidth]{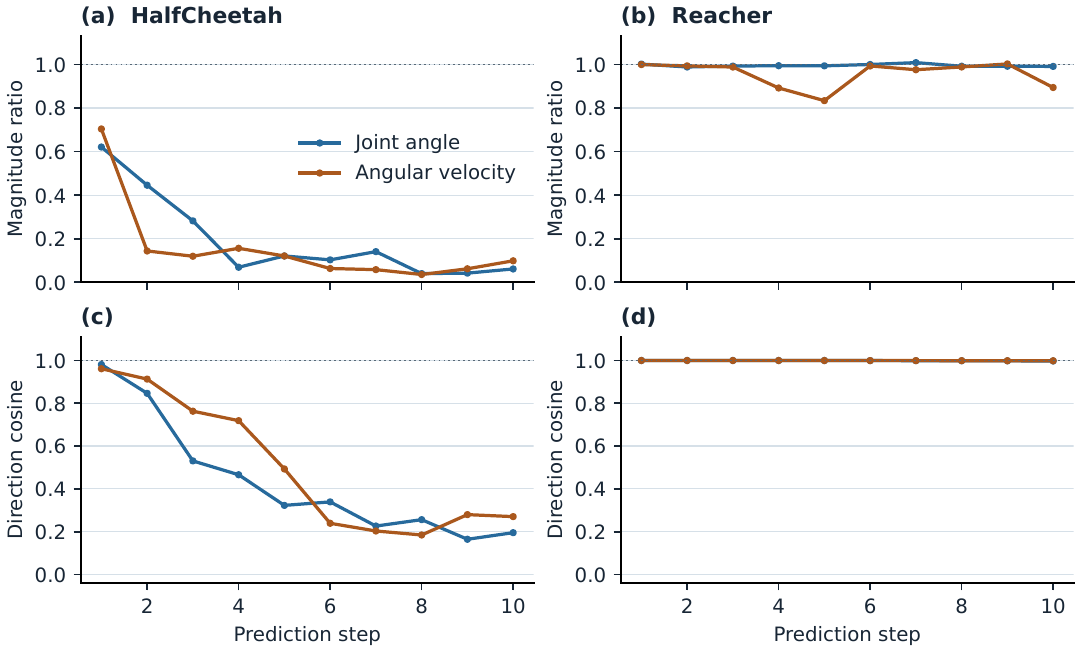}
\caption{Response fidelity for physically valid initial-state perturbations, aggregated over 15 final models per environment. The reference magnitude ratio is one.}
\label{fig:physical}
\end{figure*}

The physical-response experiment tells a different story (Figure~\ref{fig:physical}). For intermediate-magnitude interventions, the predicted response magnitude at horizon 10 on HalfCheetah is only 3.7--6.9\% of the true joint-position response and 8.6--10.7\% of the true joint-velocity response. The corresponding ranges on Reacher are 98.8--99.4\% and 87.7--90.1\%. This discrepancy motivates direct supervision of model-induced errors.

\subsection{Main results}
\begin{table*}[t]
\centering
\small
\caption{HalfCheetah evaluation across eight paired student seeds. Mean $\pm$ sample standard deviation, except divergence windows (counts across seeds). Each arm contains 151,680 seed--window combinations. Window quantiles are computed within each model before averaging across seeds.}
\label{tab:main}
\begin{tabular}{lcccccc}
\toprule
Method & H1 NRMSE & H50 NRMSE & H50 median & H50 P99.9 & Propagation MSE & Divergence\\
\midrule
B5 & .1988$\pm$.0077 & 1.2280$\pm$1.7469 & .3716$\pm$.0069 & \textbf{1.9148}$\pm$.4565 & .4705$\pm$.7531 & 8\\
B5+Aug & \textbf{.1986}$\pm$.0076 & .8130$\pm$.5234 & .3725$\pm$.0084 & 2.0020$\pm$.5789 & .2527$\pm$.1121 & 9\\
PAT & .2031$\pm$.0071 & \textbf{.6039}$\pm$.0705 & \textbf{.3661}$\pm$.0157 & 2.2280$\pm$.8977 & \textbf{.1951}$\pm$.0189 & \textbf{1}\\
\bottomrule
\end{tabular}
\end{table*}

\begin{figure*}[t]
\centering
\includegraphics[width=0.87\textwidth]{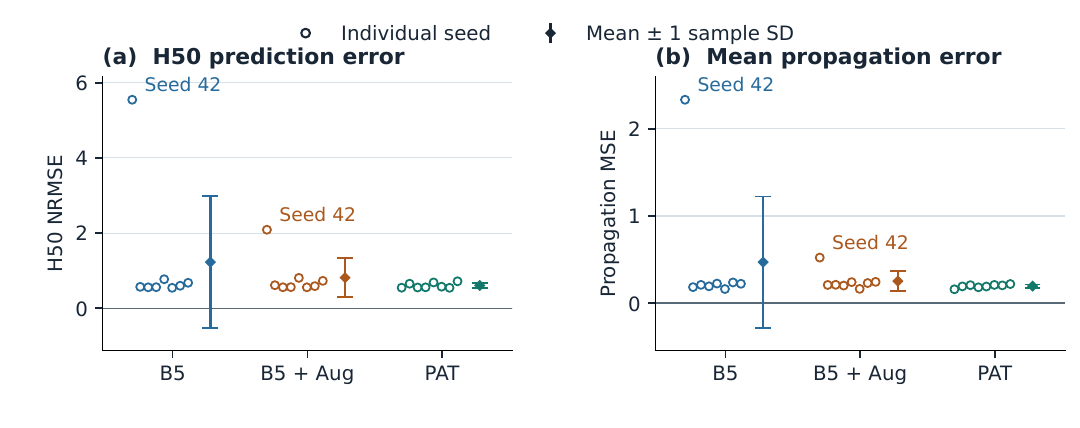}
\caption{Across-seed distributions of endpoint NRMSE and horizon-averaged propagation MSE. Each point is a trained student; diamonds and bars denote mean $\pm$ one sample standard deviation. The symmetric bars may extend below zero.}
\label{fig:seeds}
\end{figure*}

\begin{figure*}[t]
\centering
\includegraphics[width=0.87\textwidth]{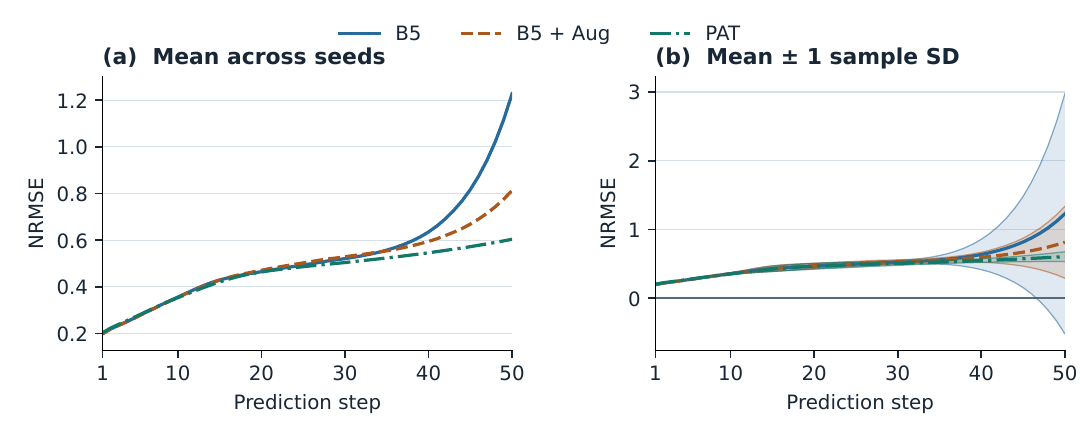}
\caption{Mean prediction curves across eight seeds. Shading denotes mean $\pm$ one sample standard deviation, describing across-seed dispersion rather than a confidence interval.}
\label{fig:mean}
\end{figure*}

Table~\ref{tab:main} summarizes the matched-budget evaluation. Compared with B5+Aug, PAT achieves a 22.79\% reduction in mean horizon-averaged propagation MSE, with improvements observed in seven of eight paired seeds. The median within-seed relative reduction is 10.12\%, with a 95\% crossed-bootstrap interval of 1.04--19.96\%. These results provide evidence that incorporating prediction-induced deviations into the training distribution mitigates recursive error propagation beyond conventional physical data augmentation.

At horizon 50, PAT achieves a 25.73\% reduction in mean NRMSE and an 86.54\% reduction in across-seed standard deviation relative to B5+Aug. Improvements are observed in six of eight paired seeds, with a median paired difference of $-0.00873$. Figures~\ref{fig:seeds} and \ref{fig:mean} illustrate the resulting changes in long-horizon prediction performance and across-seed variability. Complete paired uncertainty estimates and per-seed results are provided in Table~\ref{tab:paired} and Appendix~\ref{app:perseed}.

The changes across horizons reveal a trade-off between local prediction and recursive propagation: H1 NRMSE increases by a paired median of 0.00419 as propagation MSE decreases. The average H50 P99.9 also increases, while sustained divergence becomes less frequent on the evaluation panel. Divergence window counts are 8, 9 and 1 for B5, B5+Aug and PAT, corresponding to 4, 5 and 1 seed--episode events across two distinct episodes. Together, these results motivate examining how roll-in training changes both continuation from erroneous inputs and the states encountered during natural rollouts.

\begin{table}[t]
\centering\small
\caption{Paired differences, PAT minus B5+Aug. Intervals use crossed seed and episode bootstrap.}
\label{tab:paired}
\begin{tabular}{lrrr}
\toprule
Metric & Median & 95\% interval & Better\\
\midrule
H1 & .00419 & [.00211,.00832] & 1/8\\
H50 & -.00873 & [-.10225,.01238] & 6/8\\
H50 median & -.00410 & [-.02353,.00652] & 5/8\\
H50 P99.9 & -.03968 & [-.17183,.22270] & 4/8\\
$M_p$ & -.02255 & [-.05984,-.00197] & 7/8\\
Relative $M_p$ & -10.12\% & [-19.96,-1.04]\% & 7/8\\
\bottomrule
\end{tabular}
\end{table}

On the additional 100-episode validation panel, six of eight students improve H50 and seven improve propagation MSE. The newly trained three-seed cohort and the later two-seed cohort show smaller or mixed improvements; Appendix~\ref{app:extended} provides details.

\subsection{Ablation study}
Replacing nominal auxiliary observations with physically perturbed ones (B5+Aug) yields a median H50 difference of $+0.00789$ relative to B5. Roll-in replacement yields $-0.00873$ relative to B5+Aug and reduces propagation MSE in seven of eight seeds (Table~\ref{tab:paired}). An alternative loss that explicitly matches physical responses does not consistently improve long-horizon fidelity in HalfCheetah (Appendix~\ref{app:prm}).

\subsection{Mechanistic analysis}
\label{sec:mechanism}
\paragraph{Shared inputs versus visited states.}
A decrease in the natural-rollout propagation term can result from changes in the model mapping or from changes in the inputs visited by that mapping. After removing the two validation episodes containing divergence, PAT still reduces H50 propagation MSE by 7.9--12.4\% across three students, while local MSE slightly increases.

To isolate the effect of the learned transition from changes in naturally visited states, we evaluate all student models using identical erroneous observations generated by two independent references at five roll-in depths.

PAT achieves lower H20 continuation error in 27 of the 30 reference--depth--student combinations. After accounting for the corresponding clean-input error, PAT also reduces the excess MSE associated with erroneous initialization in 19 combinations. These results indicate that roll-in training can improve continuation from shared prediction-induced deviations, independently of changes in the natural rollout distribution.

\begin{figure*}[t]
\centering
\includegraphics[width=0.87\textwidth]{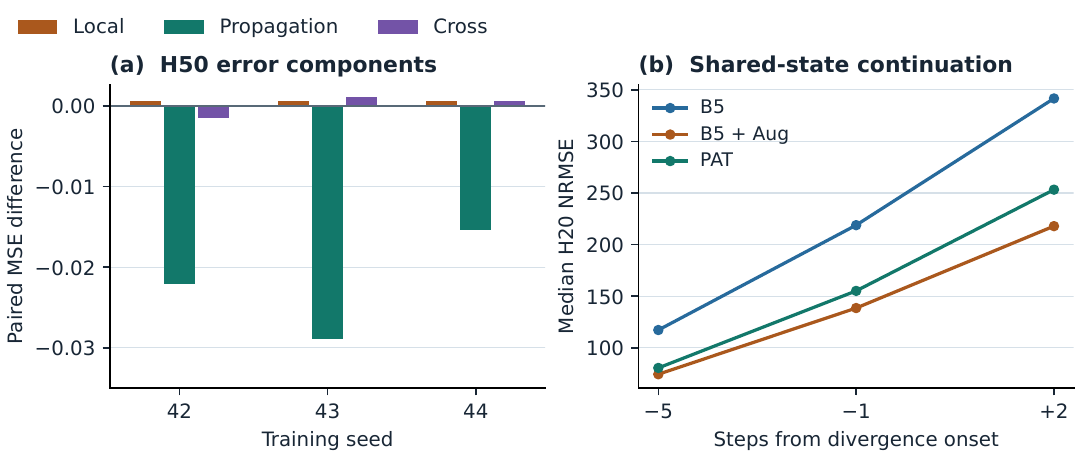}
\caption{Mechanistic diagnostics. The left panel shows H50 squared-error components for PAT minus B5 + Aug after excluding two divergent validation episodes. The right panel compares continuation from shared baseline states near divergence onset. Step $+2$ is the third consecutive threshold crossing.}
\label{fig:mechanism}
\end{figure*}

\paragraph{State swaps near divergence.}
To distinguish divergence prevention from post-divergence recovery, we conduct controlled state-swap experiments near sustained divergence events. Baseline predicted states at the third consecutive threshold violation are transferred to PAT, while the subsequent action sequences remain unchanged.

All seven event-aligned continuations remain divergent when initialized from these high-error baseline states. In contrast, initializing the three student arms from the corresponding states naturally visited by PAT leads to stable continuation. The seven events represent five starting windows from two validation episodes.

These results suggest that, in the examined cases, the principal benefit of PAT arises from modifying the rollout trajectory before sustained divergence occurs. Rather than recovering from severely corrupted states, PAT helps prevent entry into regions associated with persistent prediction instability (Figure~\ref{fig:mechanism} and Appendix~\ref{app:cases}).

\section{Discussion}

\paragraph{Training distribution and long-horizon reliability.}
Our results highlight the importance of training input distributions in recursive dynamics prediction. Conventional multi-step objectives improve prediction accuracy over a finite horizon, while PAT additionally exposes the model to structured deviations accumulated during reference rollouts. The observed reduction in propagation MSE suggests that improving continuation from prediction-induced inputs provides a complementary approach to improving local transition accuracy.

\paragraph{Divergence prevention versus recovery.}
The shared-input and state-swap experiments provide complementary perspectives on the underlying mechanism. While PAT improves continuation from many shared erroneous observations, the examined sustained divergence cases indicate that its primary benefit arises before severe instability develops. This distinction suggests that preventing entry into high-error regions can be an important objective in long-horizon dynamics learning.

\paragraph{Limitations and future directions.}
Roll-in predictions may bring observations from distinct physical trajectories closer together, creating similar inputs associated with different future targets. For identical inputs and actions with equally weighted targets $y_1$ and $y_2$, the squared prediction loss for a deterministic output $v$ is
\begin{equation}
\frac{\|v-y_1\|^2+\|v-y_2\|^2}{2}
=\left\|v-\tfrac{y_1+y_2}{2}\right\|^2+\tfrac14\|y_1-y_2\|^2 .
\end{equation}
In the training bank, near-conflicting pairs, identified by an input RMS distance of at most 0.01 and an H5 target RMS distance of at least 0.1, occur more frequently among roll-in inputs than among clean inputs. History-conditioned or probabilistic dynamics models offer promising directions for resolving this supervision ambiguity. Experiments stratified by initial prediction error could further characterize the effective range of roll-in supervision, informing adaptive roll-in depth and reference model selection. The current matched-budget evidence is centered on HalfCheetah, and further experiments are needed to establish broader applicability, particularly under policy-induced rollouts and on additional dynamics tasks. Preliminary Reacher results are provided in Appendix~\ref{app:reacher}.

\section{Conclusion}

We study long-horizon world model prediction through the distinction between local prediction accuracy, physical response fidelity, and recursive error propagation. PAT incorporates model-generated deviations into multi-step training through offline roll-in observations and same-branch supervision. In matched-budget HalfCheetah experiments, it reduces propagation MSE across seven of eight paired seeds without changing the inference architecture. Shared-input and state-swap diagnostics suggest that, in the examined divergence cases, the benefit arises primarily before entry into high-error regions. These findings highlight training input distribution design as a promising approach to improving long-horizon prediction reliability.

\bibliography{ref}
\bibliographystyle{iclr2027/iclr2027_conference}

\clearpage
\appendix
\section{Finite-horizon bound}
From Eq.~\eqref{eq:finite} and the triangle inequality,
\begin{align}
\|e_{t+h}\| \leq {}& \|\Phi(t+h,t)\|\|e_t\|\\
&+\sum_{k=t}^{t+h-1}\|\Phi(t+h,k+1)\|
(\|\delta_k\|+\|r_k\|).\nonumber
\end{align}
Dropping the residual terms yields a first-order approximation rather than a bound on the nonlinear rollout. The exact decomposition in Eq.~\eqref{eq:decomp} is used for all reported propagation MSE values.

\section{Training protocol and alignment}
\begin{enumerate}
\item Fit the training normalization and train the reference B5 transition.
\item Restore training snapshots, generate matched nominal and perturbed trajectories, and record true observations and actions.
\item For each branch and $L\in\{1,3,5\}$, cache its clean observation, frozen roll-in prediction and aligned five-step actions and labels.
\item For each paired seed, initialize three students identically. At every update, sample 64 ordinary windows and 16 auxiliary pairs. Construct inputs for the three arms as in Section~\ref{sec:method}.
\item Unroll each student for five steps, minimize Eq.~\eqref{eq:loss}, clip gradients and update. Retain the final 40,000-step weights.
\end{enumerate}
Normalization uses per-component training statistics with unit scales for near-constant components. The teacher and student share the same normalization. The roll-in cache contains no evaluation trajectories. The five-step loss is equally weighted across prediction steps and observation dimensions. For depth five, the last student target is the tenth successor of the source branch.

\section{Physical-response matching ablation}
\label{app:prm}
For paired physical trajectories let $q_{i,h}=z_{i,h}^{\epsilon}-z_{i,h}^{0}$ and let $\hat q_{i,h}$ be the corresponding difference between predicted trajectories. We tested
\begin{equation}
\mathcal L_{\rm PRM}=\mathcal L+
\beta\,\operatorname{mean}_{i,h,j}
\left(\frac{\hat q_{i,h,j}-q_{i,h,j}}
{\max(\operatorname{RMS}(q_{i,h}),m_{g,h},10^{-5})}\right)^2,
\end{equation}
where $m_{g,h}$ is the median RMS response for the same physical variable and perturbation magnitude in the training bank. Both predicted branches participate in gradient computation.

For a ten-step response horizon, $\beta=0,0.05,0.10$ yield H10 relative response RMSE 1.002, 1.003 and 1.004 and magnitude ratios 0.127, 0.108 and 0.094. A five-step response objective with $\beta=0.25$ yields 74 sustained divergence windows at 40,000 updates across three seeds. The final PAT objective contains no response loss.
\begin{figure*}[t]
\centering
\includegraphics[width=0.88\textwidth]{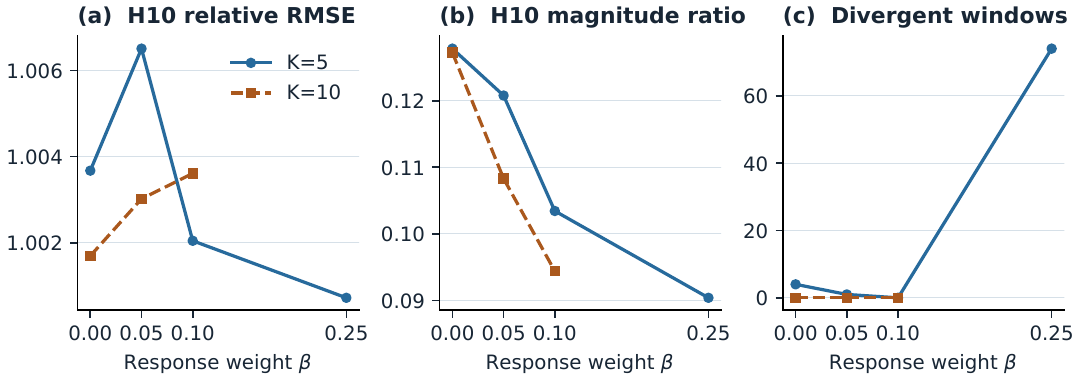}
\caption{PRM validation ablation. Response metrics are three-seed medians; sustained divergence windows are summed across seeds.}
\end{figure*}

\section{Extended validation}
\label{app:extended}
The additional 100 episodes provide 94,800 common H50 starting windows. In the original three newly trained seeds (45--47), H50 and window median improve in two seeds, P99.9 in three, and median relative propagation MSE changes by $-1.8\%$, short of the predefined 5\% reduction criterion. Neither arm has divergence events in this cohort. The two later seeds (1729 and 3407) both improve propagation MSE, with median relative change $-6.6\%$, while only 1729 consistently improves the other metrics. Across all eight seeds, six improve H50 and seven improve propagation MSE.

\section{Per-seed results and additional curves}
\label{app:perseed}
The reductions in mean H50 NRMSE and its across-seed dispersion are strongly influenced by seed 42, for which B5, B5+Aug and PAT yield 5.5470, 2.0887 and 0.5469, respectively. The paired medians and bootstrap intervals in Table~\ref{tab:paired} characterize changes across seeds and episodes alongside these aggregate results.
\begin{table}[h]
\centering\small
\caption{Final paired differences and sustained divergence window counts (B5 / B5+Aug / PAT).}
\begin{tabular}{rrrrc}
\toprule
Seed & $\Delta$H50 & $\Delta$P99.9 & $\Delta M_p$ & Counts\\
\midrule
42 & -1.54177 & -.13825 & -.36368 & 1/1/0\\
43 & .04027 & 2.11625 & -.01669 & 0/2/1\\
44 & -.00631 & .01068 & -.00399 & 0/0/0\\
45 & -.00569 & .01190 & -.02013 & 0/0/0\\
46 & -.12046 & -.18624 & -.05050 & 2/0/0\\
47 & .01672 & -.19438 & .04565 & 0/0/0\\
1729 & -.04487 & -.09004 & -.02643 & 0/0/0\\
3407 & -.01114 & .27811 & -.02497 & 5/6/0\\
\bottomrule
\end{tabular}
\end{table}
Episode-only resampling, holding the eight students fixed, yields H50 paired interval $[-0.02107,-0.00256]$. Seed-only resampling yields $[-0.12046,0.01672]$; crossed resampling yields the interval in Table~\ref{tab:paired}. The paired episode-divergence-rate interval spans $-8.75$ to $0$ percentage points. Episode resampling retains all associated overlapping windows and recomputes pooled errors before seed aggregation.
\begin{figure*}[t]
\centering
\includegraphics[width=0.87\textwidth]{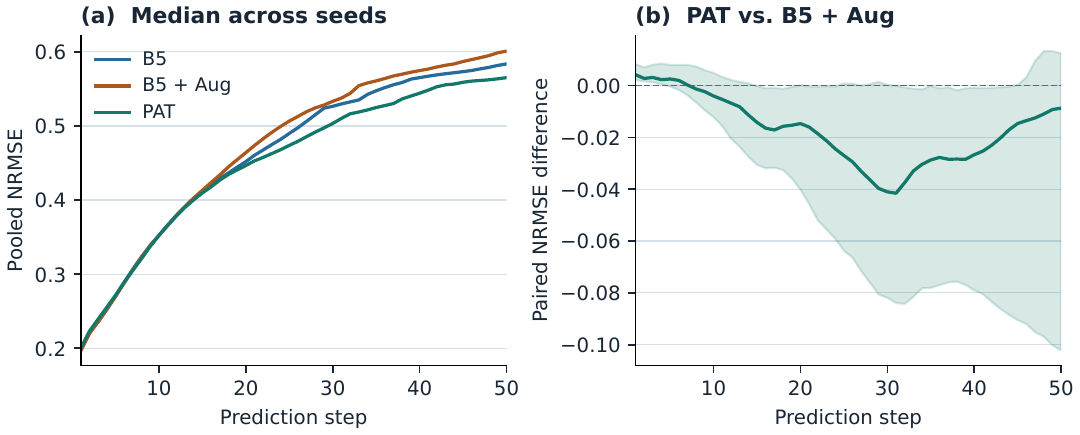}
\caption{Median test curves and paired horizon-wise NRMSE differences. For each matched seed, $\Delta_h=\mathrm{NRMSE}_{\mathrm{PAT}}(h)-\mathrm{NRMSE}_{\mathrm{Aug}}(h)$; negative values favor PAT. Shading denotes pointwise 95\% crossed-bootstrap intervals.}
\end{figure*}
\begin{figure*}[t]
\centering
\includegraphics[width=0.82\textwidth]{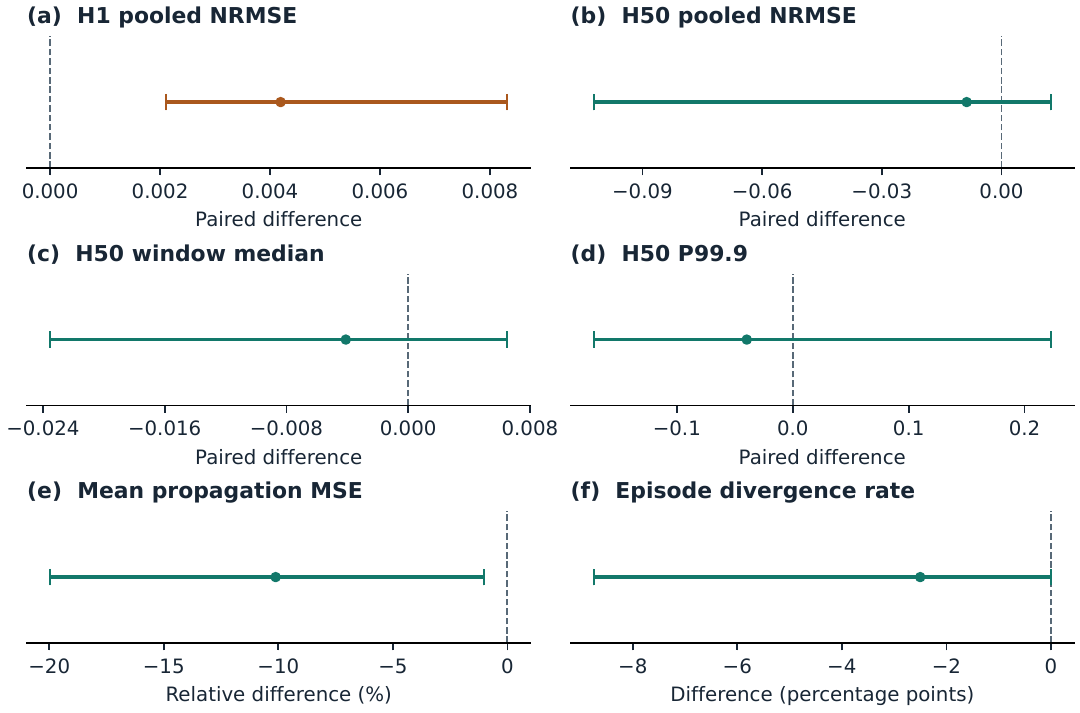}
\caption{Paired endpoint effects with 95\% crossed-bootstrap intervals. For a metric $M$, each seed contributes $\Delta M=M_{\mathrm{PAT}}-M_{\mathrm{Aug}}$ (relative propagation MSE: $100\%\times\Delta M/M_{\mathrm{Aug}}$). Negative values favor PAT. Episode divergence rates use mean paired differences in percentage points; other panels use median paired differences.}
\end{figure*}

\section{Divergence cases}
\label{app:cases}
\begin{figure*}[t]
\centering
\includegraphics[width=0.84\textwidth]{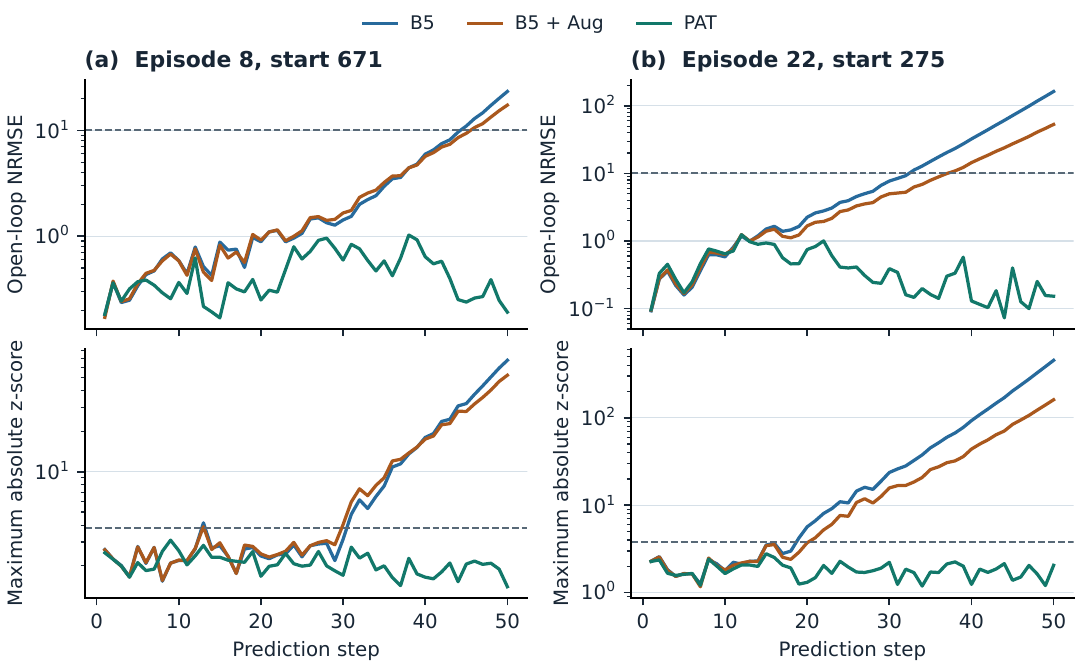}
\caption{Matched validation cases. Top: open-loop prediction errors with threshold 10. Bottom: maximum absolute standardized observation and its training-calibrated reference threshold.}
\label{fig:cases}
\end{figure*}

In seed 3407, the six divergence windows in B5+Aug disappear in PAT while H50 decreases by 1.53\% and propagation MSE by 10.24\%; P99.9 nevertheless increases from 2.7258 to 3.0039. In seed 43, P99.9 increases from 1.733 to 3.849 and one sustained divergence window remains. Figure~\ref{fig:cases} illustrates matched validation trajectories and an empirical training-support proxy.
\section{Preliminary Reacher evaluation}
\label{app:reacher}
We conducted a short-budget Reacher-v5 pilot using seed 42, with 400 student optimization updates per arm and 9,600 validation windows from 200 episodes. Table~\ref{tab:reacher} reports the resulting pooled NRMSE and sustained divergence counts. The three arms achieve similar one-step accuracy, with a small increase in H50 NRMSE for PAT relative to B5+Aug. No sustained divergence is observed in this pilot. A fully trained multi-seed comparison on Reacher remains future work.
\begin{table}[h]
\centering\small
\caption{Preliminary Reacher-v5 validation results after 400 updates (seed 42).}
\label{tab:reacher}
\begin{tabular}{lrrr}
\toprule
Method & H1 NRMSE & H50 NRMSE & Divergence windows\\
\midrule
B5 & 0.083129 & 1.054389 & 0\\
B5+Aug & 0.082937 & 1.061832 & 0\\
PAT & 0.082936 & 1.067069 & 0\\
\bottomrule
\end{tabular}
\end{table}
\clearpage
\end{document}